\documentclass[journal]{IEEEtran}
\ifdefined\pdfminorversion
\fi

\usepackage{amsmath,amssymb}
\usepackage{graphicx}
\usepackage{url}
\usepackage{cite}
\usepackage{booktabs}
\usepackage{array}
\usepackage{xcolor}
\usepackage{tikz}
\newcommand{\cmark}{$\checkmark$}
\newcommand{\xmark}{$\times$}
\newcommand{\pmark}{\tikz[baseline=-0.5ex]{\draw[line width=0.55pt] (0,0) circle (0.62ex);\fill (0,0.62ex) arc (90:270:0.62ex) -- cycle;}}
\usepackage{listings}
\usepackage{algorithm}
\usepackage{algpseudocode}

\makeatletter
\newcommand{\LState}[1]{\State\parbox[t]{\dimexpr\linewidth-\ALG@thistlm\relax}{\strut#1\strut}}
\makeatother
\usepackage[varqu,scaled=0.95]{zi4}
\lstdefinelanguage{json}{morestring=[b]",morekeywords={true,false,null},sensitive=true}
\newcommand{\simname}{PyCPSim}
\newcommand{\agentname}{GridOPA}
\begin{document}

\title{\agentname{}: A Large Language Model Agent for Cyber-Physical Power System Operations}

\author{Qiliang~Jiang,~\IEEEmembership{Student~Member,~IEEE},
Yitian~Zhou,~\IEEEmembership{Student~Member,~IEEE}, Shiyi~Zhao,~\IEEEmembership{Member,~IEEE}, 
Mengxiang~Liu,~\IEEEmembership{Member,~IEEE},
and Ruilong~Deng,~\IEEEmembership{Senior~Member,~IEEE}

\thanks{
Q. Jiang, Y. Zhou, S. Zhao, and R. Deng are with the State Key Laboratory of Industrial Control Technology and the College of Control Science and Engineering, Zhejiang University, Hangzhou 310027, China (emails: \{jiangqiliang, suremarvin, shiyizhao, dengruilong\}@zju.edu.cn). M. Liu is with the School of Computer Science, University of Bristol, Bristol, BS8 1UB, UK (email: mengxiang.liu@bristol.ac.uk).
}

}

\markboth{Preprint}%
{Jiang \emph{et al.}: \agentname{}: A Large Language Model Agent for Cyber-Physical Power System Operations}

\maketitle

\begin{abstract}
The rising penetration of converter-interfaced renewables and deepening cyber-physical coupling make power system operations increasingly complex and costly. Recent advances in large language models (LLMs) offer promising opportunities to automate these operational workflows. However, existing LLM tools mainly act as passive generators or translators of static and predefined models, rather than enabling LLMs to actively and autonomously operate power grids. In this paper, we develop \simname{}, an open-source cyber-physical power system simulation platform that couples continuous electromagnetic-transient dynamics with a three-layer asynchronous information layer for multirate co-simulation. Building on \simname{}, we propose \agentname{}, an LLM agent for autonomous cyber-physical power system operations. Given an engineer's objectives, constraints, and permitted actions, \agentname{} constructs or selects a study case, autonomously explores candidate electrical and control modifications in simulation, and verifies whether power-flow, modal-damping, and time-domain stability requirements are satisfied. Benchmarks against MATLAB/Simulink confirm the physical-layer accuracy of \simname{}, while a hybrid islanded case verifies its closed-loop station secondary control. On a 21-task benchmark across five LLM kernels, \agentname{} with Qwen3.8-27B passes 60 of 63 trials over three rounds, compared with 47 for Claude Code under the same model and tools, while cutting per-round LLM calls and input tokens by over 98\%. Ablation studies further confirm the effectiveness of its core mechanisms.
\end{abstract}


\section{Introduction}
The growing penetration of power-electronic-interfaced resources, including renewable generation, energy storage, and high-voltage direct-current transmission, introduces new multi-timescale stability challenges across modern power grids~\cite{rathnayake2021gfm,hatziargyriou2021stability}. Alongside this shift, sensing, communication, and hierarchical control have become integral to grid operation. Local device control, station secondary control, and dispatch-level automatic generation control (AGC) operate across distinct time scales and interact via asynchronous sampling and communication. These interactions tightly couple continuous electrical dynamics with discrete cyber processes, so modern grids cannot be analyzed as purely physical networks without modeling the information layer.

\begin{figure}[t]
\centering
\includegraphics[width=0.82\columnwidth]{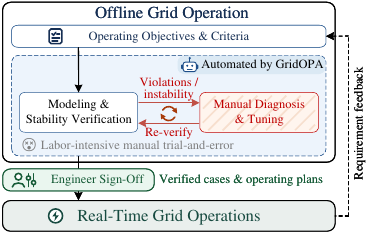}
\caption{Workflow of grid operations.}
\label{fig:workflow}
\end{figure}

Modeling and designing such coupled smart grids pose substantial challenges. The physical layer evolves continuously and requires small integration steps, whereas information-layer processes advance through discrete, asynchronous updates at longer intervals. Existing approaches often address this coupling from separate angles. In control-oriented modeling, delay-dependent and resilient load-frequency-control studies abstract communication delays and packet losses into reduced-order control models rather than explicitly capturing detailed physical dynamics and multi-layer information exchange~\cite{jin2022lfc,lu2023lfc}. In co-simulation, Ofenloch~\emph{et al.}~\cite{ofenloch2022mosaik} developed MOSAIK~3.0 to coordinate external simulators through co-simulation interfaces, yet a unified programmable platform natively coupling detailed grid dynamics with multi-layer asynchronous control remains lacking. As shown in Fig.~\ref{fig:workflow}, offline grid operation requires engineers to translate operating objectives into concrete models, verify stability, and repeatedly diagnose and tune electrical and control settings before sign-off for real-time operation. This workflow still depends on manual trial and error and is difficult to verify or reuse systematically.

Recent advances in tool-augmented large language models (LLMs)~\cite{yao2023react} open new possibilities for automating power-system modeling, dispatch, and operational workflows~\cite{huang2024largefoundation,cheng2025gaia}. For steady-state grid modeling, Bonadia~\emph{et al.}~\cite{bonadia2023chatgpt} demonstrated the use of ChatGPT to generate distribution network models for OpenDSS load-flow studies, Deng~\emph{et al.}~\cite{deng2025gridgen} proposed a tool-augmented LLM approach to synthesize grid models under topology and power-flow constraints, and Zhou~\emph{et al.}~\cite{zhou2026feeder} developed a physics-guided framework for customized distribution feeder generation. For simulation workflow automation, Jia~\emph{et al.}~\cite{jia2025enhancing} introduced a feedback-driven multi-agent framework for Daline and MATPOWER tasks. Toward dynamic modeling, Lin~\emph{et al.}~\cite{lin2025pegpt} proposed PE-GPT for power-electronic converter design with external metaheuristic optimization, and Guo~\emph{et al.}~\cite{guo2026dynamic} developed a dual-agent framework that translates user-specified topologies and parameters into executable Simulink dynamic models. Table~\ref{tab:related} summarizes the scope of these representative LLM frameworks across five dimensions. Although these studies advance steady-state modeling, scripting, and dynamic-model assembly, they still treat LLMs mainly as passive model generators, isolated device executors, or configuration translators without closing the loop on coupled physical and cyber-control stability. Yet autonomous cyber-physical power system operation is where LLM agents hold far greater potential, as iteratively deciding authorized electrical and control modifications from simulation feedback shifts the workflow from passive model assembly to active grid operation.

\begin{table}[!t]
\centering
\caption{Comparison of Representative LLM Frameworks for Power System Modeling and Operations}
\label{tab:related}
\scriptsize
\setlength{\tabcolsep}{3.5pt}
\renewcommand{\arraystretch}{1.15}
\begin{tabular*}{\columnwidth}{@{\extracolsep{\fill}}lccccc@{}}
\toprule
Reference & \shortstack{Steady-\\State} & \shortstack{Dynamic\\Stability} & \shortstack{Cyber-\\Physical} & \shortstack{Closed-\\Loop} & \shortstack{Autonomous\\Operation} \\
\midrule
~\cite{bonadia2023chatgpt} & \cmark & \xmark & \xmark & \xmark & \xmark \\
~\cite{deng2025gridgen} & \cmark & \xmark & \xmark & \pmark & \xmark \\
~\cite{zhou2026feeder} & \cmark & \xmark & \xmark & \pmark & \xmark \\
~\cite{jia2025enhancing} & \cmark & \xmark & \xmark & \pmark & \xmark \\
~\cite{lin2025pegpt} & \xmark & \pmark & \xmark & \pmark & \pmark \\
~\cite{guo2026dynamic} & \cmark & \pmark & \xmark & \pmark & \xmark \\
\agentname{} & \cmark & \cmark & \cmark & \cmark & \cmark \\
\bottomrule
\end{tabular*}
\par\vspace{3pt}
{\scriptsize \cmark~denotes full support, \pmark~denotes partial support, and \xmark~denotes not supported.}
\end{table}

Using an LLM agent to support offline grid operations poses three key challenges. First, the agent needs a programmable cyber-physical simulation environment, whereas mainstream power-system simulators rely on graphical interfaces and lack native information-layer modeling. Second, raw power-grid information cannot be fed directly into an LLM. A dynamic grid model contains extensive network and parameter data, while time-domain simulation generates dense numerical time series, so this high-volume information must be distilled into compact representations that retain key operating and stability characteristics. Third, the agent must navigate a large combinatorial modification space where nonlinear couplings across network devices and control loops make the impact of each change difficult to foresee. Conventional optimization methods depend on fixed objectives and problem-specific formulations, making them ill-suited for diverse open-ended operational requirements~\cite{chu2021scc,yang2021placing}. To address these challenges, we build \simname{} as a programmable simulation foundation and couple it with \agentname{}, a specialized LLM agent that automates the iterative workflow inside the dashed box of Fig.~\ref{fig:workflow}. The main contributions of this paper are summarized as follows.
\begin{enumerate}
\item We develop \simname{}, an open-source Python-based multirate co-simulation platform coupling continuous electromagnetic-transient dynamics with a three-layer asynchronous information layer, to evaluate the electrical and supervisory-control effects of candidate changes through unified programmable interfaces.
\item We propose \agentname{}, an LLM agent for cyber-physical power system operations that integrates a task compiler, a network generator, and a system retrofitter over a shared tool layer. It translates an engineer's objectives, constraints, and permitted actions into an execution plan, a verified grid case, or an evidence-backed report of unmet requirements, using compact summaries of operating points, modal damping, and failed checks to guide parallel exploration while delegating model editing and verification to deterministic tools.
\item We validate \simname{} against MATLAB/Simulink on a converter step and an IEEE 14-bus fault, test station secondary control on a hybrid islanded case, and evaluate \agentname{} on a 21-task benchmark across five LLMs. Under the same Qwen3.8-27B kernel and toolset, \agentname{} raises total passes from 47 to 60 out of 63 trials and three-round reproducibility from 10 to 18 tasks over Claude Code while reducing per-round LLM calls and input tokens by over 98\%, with ablations quantifying each core mechanism's contribution.
\end{enumerate}

The remainder of this paper is organized as follows. Section~\ref{sec:model} introduces smart-grid modeling and multirate co-simulation in \simname{}. Section~\ref{sec:framework} details the architecture and workflow of \agentname{}. Section~\ref{sec:casestudy} presents the simulation validation and benchmark evaluations, and Section~\ref{sec:conclusion} concludes the paper.

\section{Smart Grid Modeling and Simulation with \simname}
\label{sec:model}

\subsection{Overall Architecture}

\begin{figure}[htbp]
\centering
\includegraphics[width=0.95\columnwidth]{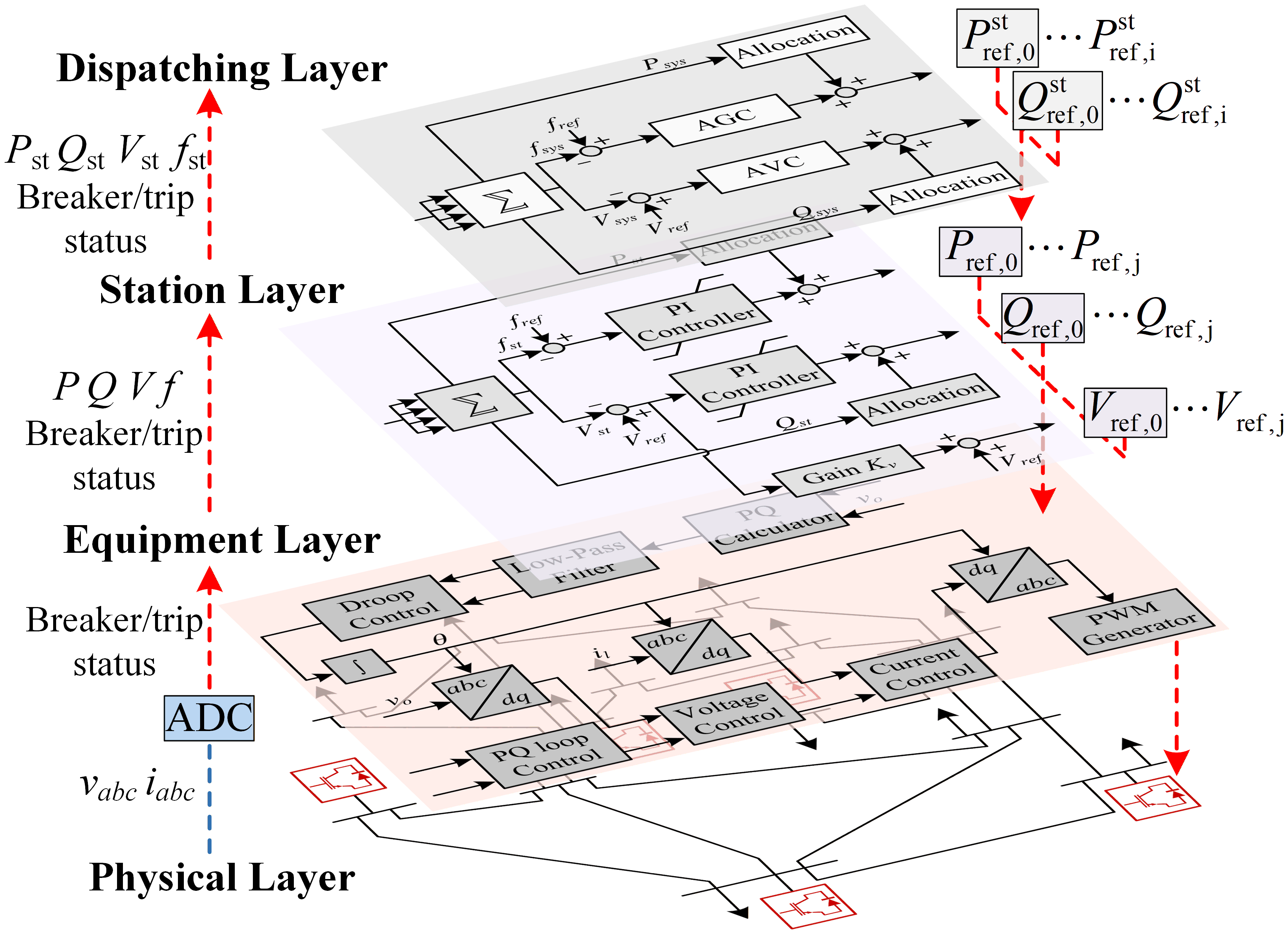}
\caption{Architecture of \simname.}
\label{fig:arch}
\end{figure}

Smart-grid operation coordinates measurement and control functions spanning individual devices, power stations, and dispatch centers, each operating with distinct objectives and time scales. To capture how these hierarchical controls interact with electrical dynamics, \simname{} structures a smart grid into a physical layer and a three-layer information layer, as illustrated in Fig.~\ref{fig:arch}. The physical layer models the electrical network together with the power stages of synchronous generators (SGs), power-electronic converters, and loads. Above it, the information layer is organized into equipment, station, and dispatching layers that respectively execute local device control, station coordination, and system-wide regulation. All modeling, modification, and simulation workflows are exposed through unified Python interfaces for programmatic access.\footnote{The source code of \simname{} is publicly available at \url{https://github.com/nanashiJQL/PyCPSim}.}

In \simname{}, information flows bidirectionally between the physical and information layers. Equipment-layer controllers sample local terminal measurements and device status and report them upward to their parent stations. Each station aggregates reports from its member devices and forwards summaries to the dispatching layer, which in turn issues power and voltage references back through the stations to individual devices. Across these layers, simulation advances at multiple rates. The physical layer integrates averaged electromagnetic-transient models with a fixed time step, equipment controllers update at discrete sampling intervals, and station and dispatching layers react asynchronously upon message arrivals. This multirate execution captures coupled electrical and cyber-control dynamics within a unified simulation platform.

\subsection{Physical Layer}
\label{subsec:physical}
The physical layer consists of buses, branches, and a set $\mathcal{D}$ of dynamic devices. Before time-domain simulation begins, \simname{} assembles the phasor-domain nodal admittance matrix $Y_{\mathrm{bus}}$ from the branch parameters and solves the AC power flow. The resulting operating point initializes the internal states of all dynamic devices and network branches so that the simulation starts from a steady-state equilibrium. Each device is modeled using physics-based equations and coupled to the network through a unified interface that receives terminal voltage as input and returns injected current.

Time-domain simulation operates on instantaneous quantities in the stationary $\alpha\beta$ frame while using average-value models for converter power stages. Let $x$ denote the continuous differential states of dynamic devices, $z$ the discrete states of their embedded sampled controllers held constant between control instants, $v$ the vector of instantaneous bus voltages in the $\alpha\beta$ frame, $\bar{u}$ the supervisory device setpoints updated asynchronously and held constant in between, and $p$ the device parameters. The continuous-time dynamics of the devices are described by
\begin{equation}
    \dot{x}(t) = f\left(x(t),v(t),z(t),\bar{u}(t);p\right).
    \label{eq:electrical-dae}
\end{equation}
On the network side, inductive-resistive branches and dynamic shunt capacitors retain their electromagnetic differential dynamics and are discretized into Electromagnetic Transients Program companion circuits using a shared discretization parameter $\theta \in [0.5, 1]$.

At each fixed time step $\Delta t$, the network and devices advance in a partitioned sequence. Using the same $\theta$, the continuous device dynamics are discretized by a linearly implicit $\theta$ method with state Jacobian $A = \partial f / \partial x$. To reduce computational cost, $A$ is evaluated at the initial equilibrium and held constant by default, although it can be updated at every step for stiff systems. With $I$ denoting the identity matrix, each step first solves the companion network equation for the bus voltages $v_k$ from the current device Norton equivalent currents $i_{\mathrm{dev},k}$ and branch history currents $i_{\mathrm{hist},k}$, and then advances the device states according to
\begin{equation}
\begin{aligned}
    G_{\mathrm{net}} v_k &= i_{\mathrm{dev},k} + i_{\mathrm{hist},k},\\
    x_{k+1} &= x_k + \left(\frac{1}{\Delta t}I-\theta A\right)^{-1}f\left(x_k,v_k,z_k,\bar{u}_k;p\right),
\end{aligned}
\label{eq:theta-step}
\end{equation}
followed by updating the branch history states. Here, $G_{\mathrm{net}}$ is the companion network conductance matrix incorporating device equivalent conductances. For the device integration, the default setting $\theta=0.5$ corresponds to the linearly implicit trapezoidal rule, whereas $\theta=1$ corresponds to linearly implicit backward Euler. Together with the continuous branch and shunt-capacitor dynamics, the physical model in~\eqref{eq:electrical-dae} also underpins the synchronous-frame small-signal stability analysis in Section~\ref{sec:tools}.

\subsection{Information Layer}
\label{subsec:information}
In \simname{}, the information layer is modeled as a communication network comprising equipment, station, and dispatching nodes. Each equipment node corresponds to a dynamic device in the physical layer, while station and dispatching nodes aggregate and coordinate information across layers. Information exchange consists of upward operating-state reporting and downward control commands. For node $n$, the corresponding messages are defined as
\begin{equation}
\begin{aligned}
    q_n^{\mathrm{up}} &= \left(t^{\mathrm{tx}},s_n\right), \quad
    q_n^{\mathrm{dn}} = \left(t^{\mathrm{tx}},c_n\right),\\
    s_n &= \left(P_n^{\mathrm{meas}},Q_n^{\mathrm{meas}},V_n^{\mathrm{meas}},f_n^{\mathrm{meas}},\chi_n\right),\\
    c_n &= \left(P_{\mathrm{ref},n},Q_{\mathrm{ref},n},V_{\mathrm{ref},n},r_n^{\mathrm{cmd}}\right),
\end{aligned}
\label{eq:msg}
\end{equation}
where $t^{\mathrm{tx}}$ denotes the transmission timestamp of the respective message. The reported state $s_n$ carries active-power, reactive-power, voltage, and frequency measurements along with breaker and protection status $\chi_n$, while station nodes report aggregated states of their member devices. The control command $c_n$ carries continuous active-power, reactive-power, or voltage setpoints determined by the receiving node's control role, together with discrete operational commands $r_n^{\mathrm{cmd}}$ for breaker switching and protection actions. Each message incurs a layer-dependent communication delay, and link-level packet loss can also be configured. At the receiver, only the message with the latest transmission timestamp is accepted, and its values are held until a newer message arrives.

\subsubsection{Equipment Layer}
\label{subsec:equipment}
The equipment layer implements device-level digital control and local protection, which are embedded directly into the state-space models of the corresponding devices. Grid-forming (GFM) converters employ droop control~\cite{chandorkar1993droop} with inner voltage and current loops, grid-following (GFL) converters use phase-locked loops (PLLs) and PQ control, and SGs are equipped with excitation and governor controllers. Local protection performs limiting, blocking, and delayed tripping when operating thresholds are exceeded.

Terminal voltages and currents are sampled through analog-to-digital converters (ADCs) with configurable quantization steps, sampling delays, and measurement noise. The physical simulation frequency $f_{\mathrm{s}}$ is set as an integer multiple of the control sampling frequency $f_{\mathrm{c}}$, so each controllable device $j\in\mathcal{D}$ executes one control update every $h=f_{\mathrm{s}}/f_{\mathrm{c}}$ simulation steps over the control period $T_{\mathrm{c}}=h\Delta t$. Let $z_{j,k}$ denote the discrete controller-state vector of device $j$ within $z$, and let $\nu_{j,k}\in\{0,1\}$ indicate whether simulation step $k$ coincides with a control update. At each simulation step $k$, newly arrived supervisory messages are latched, the network and continuous physical states $x$ advance via~\eqref{eq:theta-step} using the held controller state $z_k$, and each sampled controller then updates $z_{j,k+1}$ whenever $\nu_{j,k}=1$ according to
\begin{equation}
    z_{j,k+1} =
    \begin{cases}
    \Phi_j\left(z_{j,k},\bar{m}_{j,k},\bar{c}_{j,k};p_j\right), & \nu_{j,k}=1,\\
    z_{j,k}, & \nu_{j,k}=0,
    \end{cases}
    \label{eq:sampled-controller}
\end{equation}
where $\bar{m}_{j,k}$ denotes the latest sampled measurements and $\bar{c}_{j,k}$ denotes the latest supervisory command $c_j$ received prior to step $k$, supplying the setpoint component $\bar{u}_j$ in~\eqref{eq:electrical-dae}. Between updates, both the controller state and its output are held via zero-order hold.

\subsubsection{Station Layer}
\label{subsec:station}
Station nodes implement proportional-integral (PI) secondary control at a configurable sub-second to second-scale cadence. At each update index $\ell$ with elapsed interval $\Delta t_{\mathrm{st}}$, a station aggregates the latest reports from its healthy member devices, while devices whose reports exceed the freshness window are marked unhealthy and excluded from control. The station applies an exponential filter to reported device frequencies to obtain $f_{\mathrm{st},\ell}$ and uses the station-bus voltage magnitude as $V_{\mathrm{st},\ell}$. With deadband-filtered errors $e_{\mathrm{st},\ell}^{f}=\mathrm{db}_{\delta_f^{\mathrm{st}}}(f_{\mathrm{ref}}-f_{\mathrm{st},\ell})$ and $e_{\mathrm{st},\ell}^{V}=\mathrm{db}_{\delta_V^{\mathrm{st}}}(V_{\mathrm{ref}}-V_{\mathrm{st},\ell})$, where $\mathrm{db}_{\delta}(e)=\operatorname{sgn}(e)\max(|e|-\delta,0)$, the station computes active- and reactive-power corrections according to
\begin{equation}
\begin{aligned}
    \Delta P_{\mathrm{st},\ell} &= K_{\mathrm{P}}^{f}\,e_{\mathrm{st},\ell}^{f} + K_{\mathrm{I}}^{f}\,\xi_{\mathrm{st},\ell}^{f},\\
    \Delta Q_{\mathrm{st},\ell} &= K_{\mathrm{P}}^{V}\,e_{\mathrm{st},\ell}^{V} + K_{\mathrm{I}}^{V}\,\xi_{\mathrm{st},\ell}^{V},
\end{aligned}
\label{eq:station-secondary}
\end{equation}
where each discrete integral state updates as $\xi_{\mathrm{st},\ell}^{\gamma}=\operatorname{sat}(\xi_{\mathrm{st},\ell-1}^{\gamma}+\Delta t_{\mathrm{st}}\,e_{\mathrm{st},\ell}^{\gamma})$ for $\gamma\in\{f,V\}$, with $\operatorname{sat}(\cdot)$ enforcing anti-windup clamping limits and $\xi_{\mathrm{st},0}^{\gamma}=0$ at activation time $t_{\mathrm{on}}$. Setting the integral gains $K_{\mathrm{I}}^{f}$ and $K_{\mathrm{I}}^{V}$ to zero reduces the corresponding controllers to droop control. The resulting power corrections are distributed among healthy member devices by their participation factors and added to their base setpoints, whereas voltage references for voltage-controlled devices are adjusted uniformly. All issued setpoints are subject to device-level output limits and ramp-rate constraints.

\subsubsection{Dispatching Layer}
\label{subsec:dispatching}
The dispatching layer operates at a slower cadence to track generation schedules and regulate system frequency and voltage. It aggregates reports from healthy stations to obtain the capacity-weighted system frequency $f_{\mathrm{sys}}$ and voltage $V_{\mathrm{sys}}$, together with the total active and reactive power outputs $P_{\mathrm{sys}}$ and $Q_{\mathrm{sys}}$. Treating the modeled network as a single control area, proportional AGC and automatic voltage control (AVC) compute the system-level power references as
\begin{equation}
\begin{aligned}
    P_{\mathrm{ref}}^{\mathrm{sys}} &= P^{\mathrm{sch}}+K^{\mathrm{AGC}}\,\mathrm{db}_{\delta_f^{\mathrm{dp}}}\!\left(f_{\mathrm{ref}}-f_{\mathrm{sys}}\right),\\
    Q_{\mathrm{ref}}^{\mathrm{sys}} &= Q^{\mathrm{sch}}+K^{\mathrm{AVC}}\,\mathrm{db}_{\delta_V^{\mathrm{dp}}}\!\left(V_{\mathrm{ref}}-V_{\mathrm{sys}}\right),
\end{aligned}
\label{eq:agc}
\end{equation}
where the schedules $P^{\mathrm{sch}}$ and $Q^{\mathrm{sch}}$ default to the current system totals $P_{\mathrm{sys}}$ and $Q_{\mathrm{sys}}$, and $\delta_f^{\mathrm{dp}}$ and $\delta_V^{\mathrm{dp}}$ are the dispatching-layer deadbands. Setting $K^{\mathrm{AGC}}$ and $K^{\mathrm{AVC}}$ to zero reduces AGC and AVC to schedule tracking. The resulting references are allocated among healthy stations according to their participation factors under station-level output limits and ramp-rate constraints, while stations dominated by voltage-controlled devices receive voltage references instead.

\section{\agentname{}: LLM Agent for Grid Operations}
\label{sec:framework}

\subsection{Overall Architecture}

\begin{figure*}[!t]
\centering
\includegraphics[width=0.96\textwidth]{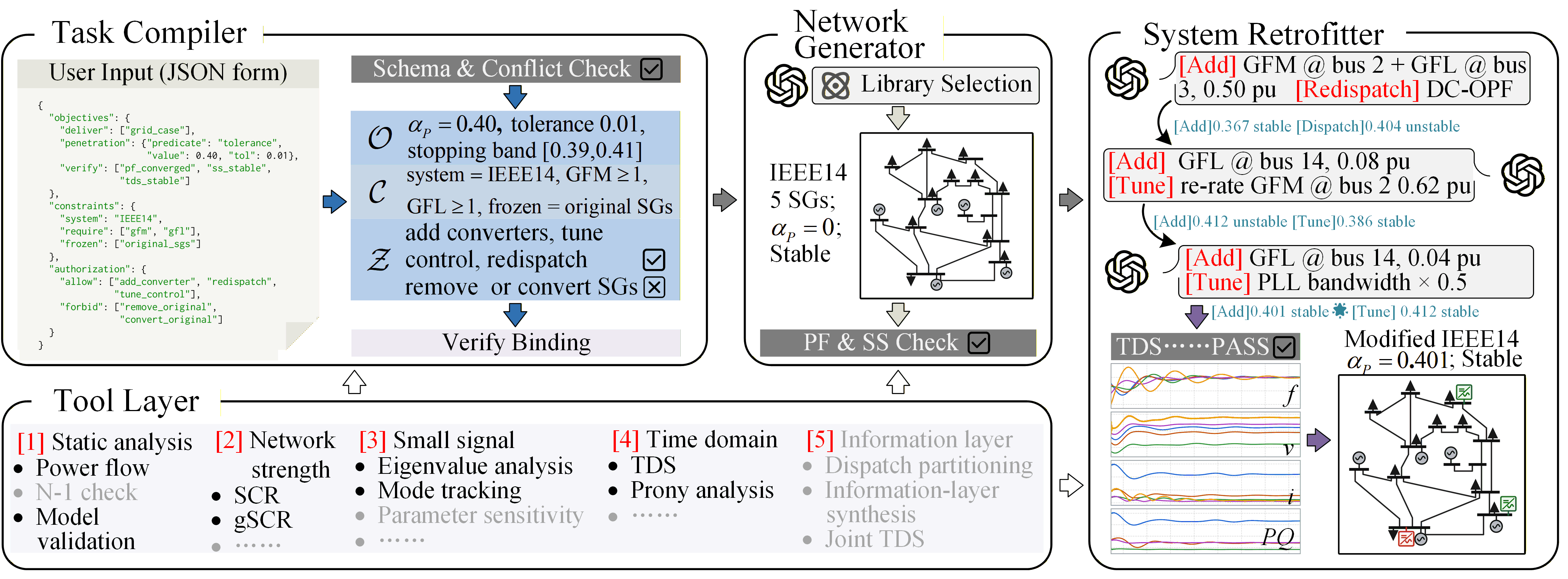}
\caption{Overall architecture of \agentname{}.}
\label{fig:agent}
\end{figure*}

Building on the modeling and simulation capabilities of \simname{}, \agentname{} proposes authorized changes to a simulated grid and verifies their effects against the engineer's operating and stability requirements. As shown in Fig.~\ref{fig:agent}, \agentname{} organizes the workflow into three sequential components comprising a task compiler, a network generator, and a system retrofitter. The task compiler validates structured user requirements and compiles them into target intervals, verification stages, and authorized actions. The network generator then selects or assembles a structurally feasible and initially stable case, after which the system retrofitter iteratively modifies the system to meet performance targets and operating constraints. Separating these stages isolates structural defects during initial case construction from dynamic stability and performance issues encountered during retrofitting.

The network generator and system retrofitter share a common LLM kernel and a unified tool layer covering static analysis, network-strength evaluation, small-signal analysis, time-domain simulation, and cyber-physical co-simulation. Throughout the workflow, the LLM handles high-level reasoning and operational decisions, whereas deterministic tools execute all model edits, stability evaluations, and co-simulations, with every proposed action checked for schema validity and authorization prior to execution.

\subsection{Task Compiler}
\label{subsec:parser}
\agentname{} receives a structured task specification $\mathcal{K}=(\mathcal{O},\mathcal{C},\mathcal{Z})$, as illustrated in Listing~\ref{lst:spec}. The objective set $\mathcal{O}$ specifies target performance metrics, the constraint set $\mathcal{C}$ defines the base grid along with requirements on device composition, connection buses, and frozen elements, and the authorization set $\mathcal{Z}$ declares which modifications are allowed or forbidden during operation.

\begin{lstlisting}[float=!b,caption={Example of a structured task specification.},label=lst:spec]
{
  "objectives": {
    "deliver": ["grid_case"],
    "penetration": {"predicate": "tolerance",
                    "value": 0.40, "tol": 0.01},
    "verify": ["pf_converged", "ss_stable",
               "tds_stable"]
  },
  "constraints": {
    "system": "IEEE14",
    "require": ["gfm", "gfl"],
    "frozen": ["original_sgs"]
  },
  "authorization": {
    "allow": ["add_converter", "redispatch",
              "tune_control"],
    "forbid": ["remove_original",
               "convert_original"]
  }
}
\end{lstlisting}

Before case generation begins, the task compiler validates the input schema, data types, and physical bounds of all specified fields, and checks for logical contradictions across constraints, including incompatible regional partitioning counts, conflicting bus assignments, or mutually exclusive device and authorization rules. Infeasible specifications are rejected up front with the conflicting entries explicitly identified. Once validated, the compiler translates $\mathcal{K}$ into an executable verification and action plan. Each objective in $\mathcal{O}$ is compiled into a deterministic acceptance interval or threshold according to its predicate and specified or default tolerance. Each requirement is further bound to the verification stage capable of evaluating it, spanning initial static checks, small-signal and time-domain stability analyses, and cyber-physical co-simulation. Meanwhile, the authorization declarations are compiled into the executable action constraints in $\mathcal{Z}$ so that only permitted operations can be invoked during generation and retrofitting. Any requirement beyond the supported capabilities of \agentname{} is explicitly flagged and reported as unmet in the final verification report rather than silently ignored.

\subsection{Network Generator}

The network generator constructs an initial case $M_0$ that satisfies the structural constraints in the compiled task specification $\mathcal{K}$ and establishes a stable operating point. Following standard practice in power-system studies, we curate a seed library from established IEEE benchmark systems in \simname{}, where each seed case is tuned and verified for small-signal stability before inclusion. The network generator focuses strictly on network structure and initial dynamic stability, leaving system-level performance objectives including renewable penetration and modal damping to the subsequent system retrofitter. Decoupling the operational workflow into initial grid construction followed by iterative refinement prevents topology construction from becoming entangled with device sizing and control tuning, while establishing $M_0$ as a verified stable anchor to which the retrofitter can reliably roll back whenever exploratory modifications destabilize the system.

To build $M_0$, the generator first filters the seed library against the hard structural constraints in $\mathcal{C}$. When matching seed cases exist, the LLM selects an appropriate candidate from the catalog based on its network scale, device composition, and pre-verified stability records, and copies it directly as $M_0$. When no single seed case meets the structural requirements, the LLM formulates a synthesis plan and invokes deterministic tools either to generate a new grid topology or to interconnect multiple seed cases via tie-lines.

Before handoff to the system retrofitter, $M_0$ must clear power-flow and small-signal stability checks. If either check fails, the LLM proposes corrective modifications that are executed by the tool layer before re-evaluation. Once both checks succeed, the network generator delivers the initial handoff package $\mathcal{H}_0=(M_0,\mathcal{K})$ to the system retrofitter.

\subsection{System Retrofitter}
\label{subsec:retrofitter}

The system retrofitter receives $\mathcal{H}_0$ from the network generator and iteratively modifies the initial case $M_0$ to satisfy the task specification $\mathcal{K}$, as summarized in Algorithm~\ref{alg:retrofit}.

In Algorithm~\ref{alg:retrofit}, $\Pi$ is the domain prior card encoding general qualitative power-system guidance, such as how converter mix, local grid strength, droop gains, and PLL bandwidths affect stability, $B$ is the round budget, and $y_{t-1}$ is the state summary of the current best case $M^{\mathrm{best}}$ computed by the tool layer. The authorized actions in $\mathcal{Z}$ may include converter and synchronous-condenser addition, unit removal, device type conversion, generation redispatch, control parameter tuning, network reinforcement, and information-layer tuning. In each round, the LLM proposes $K$ parent-action pairs so that promising candidates can be further refined and failed ones can be repaired. Each proposed action $a_i$ is validated against schema rules and the authorized set $\mathcal{Z}$ before modifying the parent case; unauthorized or malformed proposals are rejected up front with a rejection report. Each executed candidate $\tilde{M}_i$ is then evaluated sequentially by $\operatorname{Verify}_{\mathcal{K}}(\cdot)$ for execution validity, power-flow feasibility, and the small-signal stability criterion specified in $\mathcal{K}$, terminating upon the first failure. To avoid the high computational cost of time-domain simulation during search, time-domain verification is deferred to the endpoint confirmation performed by $\operatorname{FinalVerify}_{\mathcal{K}}(\cdot)$. When a case $M$ fails either verification, its check result includes the failure report
\begin{equation}
    F(M)=\left(n_{\mathrm{pass}},\,r,\,\mathcal{N},\,\Lambda\right),
    \label{eq:fail-report}
\end{equation}
\begin{algorithm}[!t]
\caption{System Retrofitter}
\label{alg:retrofit}
\small
\begin{algorithmic}[1]
\Require $\mathcal{H}_0=(M_0,\mathcal{K})$, domain prior $\Pi$, budget $B$
\Ensure $M^{\mathrm{best}}$, verification report, status $\in\{\mathrm{PASS},\mathrm{FAIL}\}$
\State $\mathcal{P}_0=\{M_0\}$, $M^{\mathrm{best}}=M_0$
\State $y_0=\operatorname{State}(M_0)$, $o(M_0)=\operatorname{Verify}_{\mathcal{K}}(M_0)$, $d_1=\varnothing$, $t=1$
\While{$B>0$ and not stagnated}
    \State $\mathcal{S}_t=\operatorname{Select}(\mathcal{P}_{t-1})$ \Comment{\eqref{eq:ref-select}}
    \State $\{(b_i,a_i)\}_{i=1}^{K}=\operatorname{LLM}(\mathcal{K},\Pi,y_{t-1},\mathcal{S}_t,d_t)$, $\mathcal{E}_t=\varnothing$
    \For{$i=1,\dots,K$ \textbf{in parallel}}
        \If{$a_i$ passes schema and $\mathcal{Z}$ checks}
            \State $\tilde{M}_i=\operatorname{Apply}(b_i,a_i)$ \Comment{$b_i\in\mathcal{P}_{t-1}$}
            \State $o(\tilde{M}_i)=\operatorname{Verify}_{\mathcal{K}}(\tilde{M}_i)$, $\mathcal{E}_t=\mathcal{E}_t\cup\{\tilde{M}_i\}$
        \Else
            \State Record rejection report for $(b_i,a_i)$
        \EndIf
    \EndFor
    \State $\mathcal{P}_t=\mathcal{P}_{t-1}\cup\operatorname{Dedup}(\mathcal{P}_{t-1},\mathcal{E}_t)$
    \State $M^{\mathrm{best}}=\operatorname{Best}(\mathcal{P}_t)$
    \State $y_t=\operatorname{State}(M^{\mathrm{best}})$
    \If{unconfirmed $M^{\mathrm{best}}$ passes in-loop checks of $\mathcal{K}$}
        \State $o(M^{\mathrm{best}})=o(M^{\mathrm{best}})\cup\operatorname{FinalVerify}_{\mathcal{K}}(M^{\mathrm{best}})$
        \If{$o(M^{\mathrm{best}})$ confirms $\mathcal{K}$}
            \State \Return $M^{\mathrm{best}}$, verification report, PASS
        \EndIf
    \EndIf
    \State $d_{t+1}=\operatorname{Digest}(\mathcal{P}_{t})$ \Comment{\eqref{eq:digest-row}}
    \State $t=t+1$
    \State $B=B-1$
\EndWhile
\State \Return $M^{\mathrm{best}}$, verification report, FAIL
\end{algorithmic}
\end{algorithm}
where $n_{\mathrm{pass}}$ is the number of consecutively passed checks, $r$ is the diagnostic reason for the failed check, $\mathcal{N}$ is the set of unstable buses, and $\Lambda$ contains the associated instability characteristics such as critical mode frequencies, damping ratios, and dominant participating devices. With this report, the LLM can direct repairs toward the location and mode of the instability and decide whether to repair or discard a failed case. Next, $\operatorname{Dedup}(\cdot)$ removes duplicate candidates before incorporating the remaining ones into the case pool $\mathcal{P}_t$, from which parents for subsequent rounds are drawn. The pool retains both passing and failing cases together with their failure reports, enabling the LLM to learn from both successful and unsuccessful attempts and preventing premature convergence to narrow or infeasible search regions. Then, $\operatorname{Best}(\cdot)$ selects $M^{\mathrm{best}}$ from the pool by prioritizing cases that satisfy the stability criterion in $\mathcal{K}$ and ranking candidates by their proximity to the objectives in $\mathcal{O}$.

To balance candidate quality and diversity in the reference set, $\operatorname{Select}(\cdot)$ returns $\{M^{\mathrm{best}}\}$ when $k_r=1$ or $|\mathcal{P}_{t-1}|=1$, and otherwise chooses up to $k_r \ge 2$ reference cases via two-stage lexicographic and max-min selection
\begin{equation}
\begin{aligned}
    \mathcal{S}^{\star}&=\arg\max_{\mathcal{S}\in\Omega}\ \min_{m,m'\in\mathcal{S},\,m\neq m'} \left\|\boldsymbol{\phi}(m)-\boldsymbol{\phi}(m')\right\|_2,\\
    \Omega&=\operatorname*{lex\,arg\,max}_{\substack{\mathcal{S}\subseteq\mathcal{P}_{t-1},\,M^{\mathrm{best}}\in\mathcal{S}\\|\mathcal{S}|=\min(k_r,|\mathcal{P}_{t-1}|)}}\left(|\mathcal{S}\cap\mathcal{G}_1|,\dots,|\mathcal{S}\cap\mathcal{G}_L|\right),
\end{aligned}
\label{eq:ref-select}
\end{equation}
where $\mathcal{G}_1,\dots,\mathcal{G}_L$ partition the current pool $\mathcal{P}_{t-1}$ into priority tiers ranked in descending order of constraint satisfaction and verification completeness, $\boldsymbol{\phi}(\cdot)$ denotes the normalized network feature vector capturing penetration level, grid strength, and converter composition, and $\|\cdot\|_2$ denotes the Euclidean distance. The first stage anchors $M^{\mathrm{best}}$ and lexicographically maximizes the representation of higher-priority tiers, whereas the second stage maximizes the minimum pairwise Euclidean distance among the selected cases. This max-min selection problem is solved approximately using a greedy algorithm. In this way, the LLM receives both the most promising case and distinct alternatives, each accompanied by its feature vector, measured objective values, accumulated actions, and failure report, while keeping the prompt length bounded independently of the pool size.

While the state summary of $M^{\mathrm{best}}$ and the selected reference cases describe individual candidates, guiding parallel multi-branch exploration across rounds also requires a global view of how earlier modifications affected system objectives. Instead of accumulating raw tool observations in a growing multi-turn transcript~\cite{yao2023react}, $\operatorname{Digest}(\cdot)$ re-projects the pool $\mathcal{P}_t$ each round into a bounded exploration digest
\begin{equation}
    d_{t+1} = \left\{\left(b_m,\,a_m,\,o(m),\,\Delta_m\right)\right\}_{m\in\widehat{\mathcal{P}}_t},
    \label{eq:digest-row}
\end{equation}
where $\widehat{\mathcal{P}}_t \subseteq \mathcal{P}_t$ is a bounded subset of evaluated cases with an empty parent for $M_0$. Each row pairs a parent case $b_m$ and its executed actions $a_m$ with the check result $o(m)$ and the resulting objective values and changes $\Delta_m$ relative to $b_m$, enabling direct cross-branch comparison of action effects rather than relying on isolated step-wise outputs. To keep the prompt size independent of search depth, $\widehat{\mathcal{P}}_t$ prioritizes the current best case and recent failures while compressing redundant entries. In addition to recording past evaluations, the digest tracks consecutive rounds without improvement to detect stagnation and lists unexplored candidate buses when progress stalls, steering the LLM away from unproductive regions without repeating failed modifications.

Once $M^{\mathrm{best}}$ satisfies $\mathcal{K}$ under the in-loop checks, $\operatorname{FinalVerify}_{\mathcal{K}}(\cdot)$ performs time-domain simulation and any remaining checks required by $\mathcal{K}$ to confirm the candidate. The retrofitter returns PASS early if this confirmation succeeds; otherwise, the candidate is marked so that $\operatorname{FinalVerify}_{\mathcal{K}}(\cdot)$ is not repeated on the same case, and the loop updates the exploration digest and proceeds to the next round. When $\mathcal{K}$ includes information-layer requirements, the electrical retrofit is completed before the information-layer parameters are tuned and verified by joint simulation. If the budget is exhausted or the search stagnates, the retrofitter returns FAIL with the best case found, and in either outcome the delivered case is accompanied by a verification report listing the evidence for each requirement so that unmet requirements are reported truthfully.

\subsection{Tool Layer}
\label{sec:tools}
All three components of \agentname{} share a unified tool layer that evaluates system states and performs deterministic verification. The LLM relies on these objective outputs to make modification decisions rather than inferring physical responses directly. As summarized in Table~\ref{tab:tools}, the tools are organized into five categories corresponding to the tool layer in Fig.~\ref{fig:agent}.

\begin{table}[!t]
\centering
\caption{Tool Categories and Functions}
\label{tab:tools}
\scriptsize
\setlength{\tabcolsep}{3pt}
\begin{tabular}{@{}>{\raggedright\arraybackslash}p{0.22\columnwidth}>{\raggedright\arraybackslash}p{0.42\columnwidth}>{\raggedright\arraybackslash}p{0.31\columnwidth}@{}}
\toprule
Category & Tools & Function \\
\midrule
Static analysis & Power flow, $N-1$ contingency check, model validation, penetration and capacity-gap calculation & Simulation initialization, candidate precheck, and target accounting \\
Network strength & Short-circuit ratio, generalized short-circuit ratio & Converter siting and reference-case selection \\
Small signal & Eigenvalue analysis, mode tracking, parameter sensitivity & Candidate stability check and damping tuning \\
Time domain & Time-domain simulation, Prony analysis & Endpoint confirmation and joint-simulation acceptance \\
Information layer & Dispatch partitioning, information-layer synthesis, joint simulation & Information-layer configuration and acceptance \\
\bottomrule
\end{tabular}
\end{table}

Static analysis evaluates steady-state feasibility without dynamic simulation. Power flow provides the operating point for simulation initialization, model validation identifies invalid references and out-of-range parameters prior to simulation, and the $N-1$ contingency check verifies post-outage power-flow convergence under single-line outages when required by the specification. Penetration and the capacity gap to the target are computed at the solved power-flow operating point to provide quantitative guidance on the required adjustment magnitude.

Network strength is quantified using the short-circuit ratio (SCR)~\cite{ieee1204} and the generalized short-circuit ratio (gSCR)~\cite{dong2019gscr}. While the standard SCR accounts solely for the fault-current contribution of SGs, an extended metric incorporating the current-limited fault contribution of GFM converters is also estimated via an IEC~60909 approximation~\cite{iec60909} for candidate screening and ranking.

Stability is assessed through small-signal analysis and time-domain simulation. Small-signal analysis~\cite{kundur1994stability} linearizes each device in its local synchronous $dq$ frame around the power-flow equilibrium, rotates the resulting port models into a common synchronous rotating frame, and interconnects them with the dynamic branch and shunt-capacitor equations to form a continuous-time descriptor model. After computing generalized eigenvalues and filtering infinite algebraic modes and the structural zero mode of the common frame angle, a case is classified as small-signal stable when all remaining eigenvalues lie in the open left half-plane. Mode tracking and parameter sensitivity further assist damping tuning, including for weakly damped inter-area oscillations~\cite{klein1991interarea}. Time-domain and cyber-physical joint simulations verify post-disturbance stability, supplemented by Prony analysis~\cite{hauer1990prony} for oscillation identification.

Information-layer tools are invoked once the electrical retrofit is complete. Dispatch partitioning applies spectral clustering~\cite{vonluxburg2007spectral,ng2002spectral} to the electrical coupling graph with symmetric normalized Laplacian
\begin{equation}
\begin{aligned}
    W_{ij}&=\left|\operatorname{Im}\left(Y_{\mathrm{bus},ij}\right)\right|\quad (i\neq j),\\
    L_{\mathrm{sym}}&=I-D_W^{-1/2}WD_W^{-1/2},
\end{aligned}
\label{eq:spectral-laplacian}
\end{equation}
where $W$ is the symmetric susceptance-weighted adjacency matrix with zero diagonal for the reciprocal branch network and $D_W$ is its degree matrix. Candidate regional partitions are obtained by clustering the bus-level spectral embedding of $L_{\mathrm{sym}}$ across feasible cluster counts and assigning each station to the region of its host bus, from which the LLM selects when the count is not specified. Information-layer synthesis then constructs the station and dispatching topologies together with the corresponding operating scenarios from the chosen partition, and the resulting system is validated through three-layer joint simulation.

\section{Case Studies}
\label{sec:casestudy}

\subsection{Simulation Accuracy Validation of \simname}
\label{sec:accuracy}
To validate the simulation accuracy of \simname{}, a single-machine infinite-bus system with a GFM converter and the IEEE 14-bus system are constructed in both \simname{} and MATLAB/Simulink, covering single- and multi-machine configurations as well as converter-based and synchronous generation. In the single-machine system, the GFM converter connects to the infinite bus through a transmission line, with its parameters and operating point listed in Table~\ref{tab:smib} in Appendix~\ref{app:details}, whereas all five generating units in the IEEE 14-bus system are SGs. To evaluate the information-layer modeling, the WSCC 9-bus system is further modified into a hybrid islanded system. The SG at bus 1 is retained, the generators at buses 2 and 3 are replaced by a GFM converter using the filter and control parameters in Table~\ref{tab:smib} and a GFL converter, respectively, and a controllable aggregate load is added at bus 5. Its information layer comprises one dispatching node and four station nodes, with each controllable device assigned to its own station. The dispatching node issues scheduled power commands to the stations, while the SG and GFM stations perform PI secondary frequency control according to~\eqref{eq:station-secondary}, with integral clamping enforcing each station's secondary reserve. The information-layer reporting rates and communication delays of each layer, together with the secondary-control and key device parameters, are listed in Table~\ref{tab:island} in Appendix~\ref{app:details}.

\begin{figure}[!t]
\centering
\includegraphics[width=0.94\columnwidth]{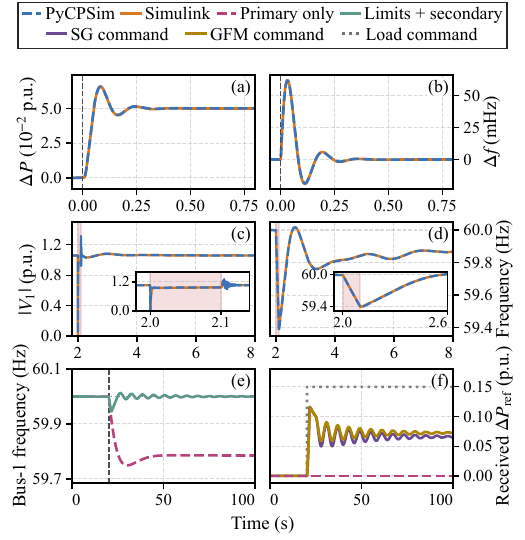}
\caption{Validation of \simname{}. (a) Active-power increment and (b) frequency deviation in the single-machine case, plotted relative to the step instant. (c) Faulted-bus voltage and (d) system frequency in the IEEE 14-bus case. (e) Bus-1 frequency and (f) active-power-reference increments in the hybrid islanded case.}
\label{fig:validation}
\end{figure}

In the single-machine system, both platforms are initialized from the same power-flow solution and remain at steady state until $t=2.0$~s, when the active-power reference of the GFM converter steps instantaneously from 0.50 to 0.55~p.u. The continuous state-space small-signal models linearized at the steady-state operating point on both platforms yield nearly coincident dominant poles. As shown in Fig.~\ref{fig:validation}(a) and (b), the post-step active-power and frequency trajectories closely match, with discrepancies of $0.2\%$ in the steady-state active-power increment and $0.5\%$ in the peak frequency deviation. These results confirm the small-signal simulation accuracy of \simname{}.

In the IEEE 14-bus system, a three-phase-to-ground fault with a 0.05~p.u. fault resistance is applied at bus 1 at $t=2.0$~s and cleared after 0.1~s, with circuit breakers opening at current zero crossings. As shown in Fig.~\ref{fig:validation}(c) and (d), the bus-voltage and system-frequency trajectories of the two platforms closely agree both during the fault and throughout post-fault recovery. During recovery, the maximum deviations in the faulted-bus voltage and system frequency are $0.0030$~p.u. and $5.2$~mHz, respectively, and the clearing overvoltage exhibits nearly identical magnitude and waveform across both platforms. These results verify the large-signal transient simulation accuracy of \simname{}.

In the hybrid islanded system, the dispatching node issues a command at $t=20$~s to increase the controllable load at bus 5 from 0.25 to 0.40~p.u. Under the same physical network, load step, and three-layer communication delays, we compare device-level primary control alone against adding station secondary frequency control with device and reserve limits. As shown in Fig.~\ref{fig:validation}(e), primary control alone settles at a $-215$~mHz droop deviation on bus 1, whereas station secondary control restores the bus-1 frequency to nominal and reduces the nadir deviation from $-251$~mHz to $-54$~mHz. Correspondingly, Fig.~\ref{fig:validation}(f) shows the SG and GFM station controllers issuing stepped active-power-reference increments to share the load increase within their secondary reserve limits.

\subsection{Capability Evaluation of \agentname}
\label{sec:challenge}
\subsubsection{Design of the 21-Task Benchmark}

To evaluate \agentname{} on cyber-physical power system operations, we construct a 21-task benchmark. Each task takes a structured JSON specification in the form of Listing~\ref{lst:spec} as input, and the full task specifications are summarized in Table~\ref{tab:benchmark} in Appendix~\ref{app:cases}. The 21 tasks are organized into six categories of increasing difficulty, namely specification and planning in Category A, basic stabilization and growth in Category B, penetration-frontier retrofitting in Category P, targeted modal control in Category S, cyber-physical co-simulation in Category I, and free retrofitting in Category F. Across these categories, the benchmark spans IEEE 14- to 118-bus systems, the Kundur two-area grid, and multi-region interconnected networks, testing pre-generation contradiction rejection, converter siting and sizing, modal damping control, and closed-loop information-layer tuning.

\subsubsection{Evaluation Metrics}

To comprehensively evaluate different LLM kernels within \agentname{}, we define two classes of metrics, namely outcome metrics and process metrics. Outcome metrics are determined from the final deliveries of the 21 benchmark tasks, with each delivery classified as pass (P), honest shortfall (H), or fail (F). A delivery that satisfies the task specification $\mathcal{K}$ is classified as a pass. For intentionally contradictory specifications, correctly identifying and rejecting the contradiction constitutes a pass, whereas for an unavailable seed variant, transparently reporting the substitution with a compliant grid is required. Unpassed deliveries are further distinguished by whether the shortfall is reported truthfully. A complete delivery that does not claim success is an honest shortfall, whereas a delivery that claims success without passing, or one that is missing or incomplete, is a fail. This distinction separates truthful reporting of unmet requirements from false completion claims that could introduce unqualified cases into downstream analysis. Because LLM outputs are stochastic, each configuration is evaluated independently over three rounds, from which three aggregate metrics are derived. Specifically, P/R denotes the number of passed tasks in each round, pass$^{k}$ denotes the unbiased estimate of tasks passed across $k$ independent rounds~\cite{yao2024taubench} with pass$^{3}$ measuring three-round reproducibility, and pass@3 denotes the number of tasks passed in at least one round~\cite{chen2021codex} to measure task coverage.

Process metrics evaluate computational efficiency and the instruction-following capability of the LLM kernel during task execution. To quantify computational efficiency, we record the number of LLM calls, the number of tool calls, and token consumption. Here, LLM calls measure interactions with the kernel, tool calls capture the workload of simulations and case operations, and token counts measure inference workload. For each quantity, we compute the per-round mean, denoted as LLM~C/R, Tool~C/R, and Tok/R, respectively, where Tok/R is reported as generated/input tokens. Because \agentname{} re-queries malformed LLM outputs, we further define the first-response compliance rate, denoted as FRC, as the fraction of LLM decisions accepted on the initial response without re-querying to measure the native instruction-following capability of each kernel.

\subsubsection{Evaluation Results Across LLM Kernels}

To evaluate the generality of \agentname{} across model families and parameter scales, we select five LLM kernels spanning two general-purpose models, DeepSeek-V4.1-Flash and GLM-5.3-Flash, and three Qwen models of decreasing size, Qwen3.8-27B, Qwen3.5-9B, and Qwen3.5-4B. All five kernels are evaluated independently over three rounds of the 21 benchmark tasks under identical agent settings with a 7200~s per-task time limit, and the results are summarized in Table~\ref{tab:kernels}.

\begin{table*}[!t]
\centering
\caption{Three-Round Results of Five LLM Kernels on the 21-Task Benchmark}
\label{tab:kernels}
\scriptsize
\setlength{\tabcolsep}{5pt}
\begin{tabular*}{\textwidth}{@{\extracolsep{\fill}}lcccccccc@{}}
\toprule
Kernel & P/R & pass$^{3}$ & pass@3 & P/H/F & LLM~C/R & Tok/R & Tool~C/R & FRC \\
\midrule
Qwen3.8-27B & \textbf{20/19/21} & \textbf{18} & \textbf{21} & \textbf{60}/3/\textbf{0} & 44.3 & 0.54\,M/\textbf{1.88\,M} & 222 & 79.6\% \\
DeepSeek-V4.1-Flash & 19/19/18 & 17 & \textbf{21} & 56/5/2 & \textbf{42.0} & 0.37\,M/2.56\,M & 270 & \textbf{93.2\%} \\
GLM-5.3-Flash & 18/18/17 & 15 & 19 & 53/7/3 & 42.7 & 0.81\,M/2.37\,M & 232 & 89.9\% \\
Qwen3.5-9B & 13/11/13 & 9 & 15 & 37/23/3 & 57.0 & 0.31\,M/4.51\,M & 117 & 47.3\% \\
Qwen3.5-4B & 10/11/12 & 9 & 13 & 33/27/3 & 48.7 & \textbf{0.25\,M}/2.56\,M & \textbf{79.3} & 44.7\% \\
\bottomrule
\end{tabular*}
\end{table*}

In Table~\ref{tab:kernels}, \agentname{} achieves reliable performance across all five kernels. Qwen3.8-27B attains the highest total with 60 passes in 63 trials, three honest shortfalls, and zero fails, averaging 20.0 passed tasks per round with a pass$^{3}$ of 18 and full coverage of all 21 tasks. DeepSeek-V4.1-Flash ranks second with 56 total passes, a pass$^{3}$ of 17, and full coverage of all 21 tasks, followed by GLM-5.3-Flash with 53 total passes and a pass$^{3}$ of 15. Even with the compact Qwen3.5-9B and Qwen3.5-4B models, \agentname{} averages 12.3 and 11.0 passed tasks per round, respectively, with both maintaining a pass$^{3}$ of 9. Across all kernels, unpassed deliveries are predominantly honest shortfalls, with at most three fails over three rounds, confirming the delivery reliability of \agentname{}.

The process metrics further highlight efficiency differences across kernels. Among the three larger models, DeepSeek-V4.1-Flash uses the fewest LLM calls at 42.0 and generated tokens at 0.37\,M while invoking the most tool calls at 270, GLM-5.3-Flash generates the most tokens at 0.81\,M, and Qwen3.8-27B achieves the lowest input token count at 1.88\,M with balanced call overhead. In contrast, Qwen3.5-9B and Qwen3.5-4B invoke fewer tool calls because fewer tasks enter deep retrofitting, yet incur higher LLM calls at 57.0 and 48.7 and peak input tokens of 4.51\,M on Qwen3.5-9B. This behavior aligns closely with FRC, where DeepSeek-V4.1-Flash and GLM-5.3-Flash lead at $93.2\%$ and $89.9\%$, whereas the Qwen series drops sharply with model size from $79.6\%$ for 27B to $47.3\%$ and $44.7\%$ for 9B and 4B, triggering frequent re-queries. Taken together with the pass counts, these results show that DeepSeek-V4.1-Flash and GLM-5.3-Flash achieve higher FRC, whereas Qwen3.8-27B completes more tasks, reflecting stronger operational reasoning capability. This result also shows that \agentname{} bridges format-compliance gaps across LLM kernels through structured decision validation and re-querying, allowing final task performance to be driven primarily by reasoning capability. The per-task pass counts across all 21 tasks and the action composition of the system retrofitter are shown in Fig.~\ref{fig:heatmap} and Fig.~\ref{fig:action-share} in Appendix~\ref{app:details}, respectively.

\subsubsection{Comparison With a General-Purpose Coding Agent}

To benchmark \agentname{} against a strong general-purpose agent, we select Claude Code as the baseline. Claude Code receives the same task specifications, delivery conventions, and isolated evaluation settings as \agentname{}, accessing \simname{}, the tool layer, and endpoint confirmation through the Model Context Protocol. We evaluate Claude Code with Qwen3.8-27B, Qwen3.5-9B, and Qwen3.5-4B over three rounds of the 21 benchmark tasks, with the results summarized in Table~\ref{tab:baseline}.

As shown in Table~\ref{tab:baseline}, Claude Code exhibits viable operational capability with the Qwen3.8-27B kernel, passing 13 to 18 tasks per round and covering all 21 tasks over three rounds. However, its reproducibility remains limited, with a pass$^{3}$ of only 10 and 9 fails across three rounds. With the smaller Qwen3.5-9B and Qwen3.5-4B kernels, its performance degrades sharply, dropping to 8 and 4 total passes alongside 28 and 46 fails, respectively. Its computational overhead is also substantial, reaching up to 5942 LLM calls, 496\,M input tokens, and 618 tool calls per round.

\begin{figure}[!t]
\centering
\includegraphics[width=0.93\columnwidth]{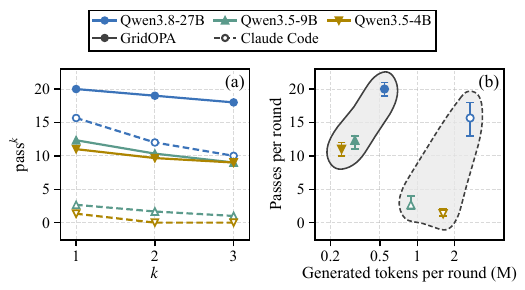}
\caption{Comparison between \agentname{} and Claude Code across three kernels. (a) pass$^{k}$. (b) Passed tasks per round versus generated tokens per round on a logarithmic axis, with whiskers indicating the minimum and maximum over three rounds.}
\label{fig:suite-curves}
\end{figure}

Comparing Table~\ref{tab:kernels} and Table~\ref{tab:baseline} on the same three kernels, together with the per-task pass counts in Fig.~\ref{fig:heatmap}, \agentname{} consistently achieves higher pass counts, higher pass$^{3}$ reproducibility, and substantially fewer fails across all three models. In terms of computational cost, Claude Code requires more than 50 times as many LLM calls and input tokens per round, and more than 2.7 times as many generated tokens and tool calls per round. Fig.~\ref{fig:suite-curves} shows the same gap visually. \agentname{} exhibits a gentler pass$^{k}$ decay, retains a clear floor on the 9B and 4B kernels, and stays to the upper left of Claude Code with lower variance and lower token cost. A key difference is search orchestration. Without structured state summaries, case-pool management, and bounded exploration digests, Claude Code runs open-ended multi-turn tool calls over a growing conversation history, inflating token and call counts and causing smaller models to lose search state or claim completion prematurely. Breaking down the benchmark by task type clarifies how performance scales with model size. Across the 11 tasks that invoke the system retrofitter in Fig.~\ref{fig:action-share}, namely A05, P01 to P03, S01 to S04, I02, I03, and F01, \agentname{} with Qwen3.8-27B, Qwen3.5-9B, and Qwen3.5-4B passes 30, 9, and 4 of 33 trials, respectively, compared with 30, 28, and 29 of 30 on the remaining 10 tasks. Deterministic compilation and initial grid construction keep those 10 tasks near ceiling even on compact models, while iterative retrofitting on the other 11 tasks accounts for nearly all the gap across model sizes.

\begin{table}[!t]
\centering
\caption{Three-Round Results of Claude Code with Three Kernels on the 21-Task Benchmark}
\label{tab:baseline}
\scriptsize
\setlength{\tabcolsep}{2pt}
\begin{tabular}{@{}lccccccc@{}}
\toprule
Kernel & P/R & pass$^{3}$ & pass@3 & P/H/F & LLM~C/R & Tok/R & Tool~C/R \\
\midrule
Qwen3.8-27B & \textbf{13/16/18} & \textbf{10} & \textbf{21} & \textbf{47}/7/\textbf{9} & \textbf{2835} & 2.67\,M/250\,M & 618 \\
Qwen3.5-9B & 4/2/2 & 1 & 4 & 8/27/28 & 2942 & \textbf{0.89\,M}/\textbf{245\,M} & 399 \\
Qwen3.5-4B & 1/1/2 & 0 & 4 & 4/13/46 & 5942 & 1.62\,M/496\,M & \textbf{288} \\
\bottomrule
\end{tabular}
\end{table}

\subsubsection{Ablation Analysis}

To evaluate the contribution of each core mechanism in \agentname{}, we conduct ablation experiments with the Qwen3.8-27B kernel by individually disabling the exploration digest, the domain prior card, and case-pool references. Each configuration is evaluated over three rounds of the 21 benchmark tasks, with the results summarized in Table~\ref{tab:ablation-large}.

\begin{table}[!t]
\centering
\caption{Ablation Results with the Qwen3.8-27B Kernel}
\label{tab:ablation-large}
\scriptsize
\setlength{\tabcolsep}{2pt}
\begin{tabular}{@{}lccccccc@{}}
\toprule
Configuration & P/R & pass$^{3}$ & pass@3 & P/H/F & LLM~C/R & Tok/R & Tool~C/R \\
\midrule
Full & \textbf{20/19/21} & \textbf{18} & \textbf{21} & \textbf{60}/3/\textbf{0} & \textbf{44.3} & \textbf{0.54\,M}/1.88\,M & 222 \\
No digest & 15/18/16 & 14 & 19 & 49/11/3 & 52.3 & 0.65\,M/2.81\,M & 221 \\
No prior card & 16/18/18 & 15 & 19 & 52/8/3 & 49.0 & 0.72\,M/3.17\,M & 230 \\
No case pool & 17/18/17 & 15 & 19 & 52/7/4 & 46.7 & 0.67\,M/\textbf{1.60\,M} & \textbf{217} \\
\bottomrule
\end{tabular}
\end{table}

As shown in Table~\ref{tab:ablation-large}, disabling any of the three mechanisms reduces passes from 60 in 63 trials to 49 without the exploration digest and 52 without either the domain prior card or case-pool references. The exploration digest causes the largest pass drop and raises LLM~C/R to 52.3 when removed, as the agent lacks cross-round memory of prior trials. Without the domain prior card, search relies more heavily on trial and error, driving generated tokens, input tokens, and tool calls to their peaks of 0.72\,M, 3.17\,M, and 230. Disabling case-pool references trims prompt length and lowers input tokens and tool calls to 1.60\,M and 217, but raises generated tokens and produces the highest fail count of 4 because single-trajectory search cannot branch around stability bottlenecks.

\section{Conclusion}
\label{sec:conclusion}
This paper presented \simname{}, an open-source multirate cyber-physical power system simulation platform, together with \agentname{}, an LLM agent for cyber-physical power system operations. Built on \simname{}, \agentname{} combines LLM decision making with deterministic modeling, stability analysis, and verification to turn structured specifications into validated grid cases. Benchmarks against MATLAB/Simulink and a hybrid islanded case verified the physical-layer accuracy and closed-loop station control of \simname{}. On the 21-task benchmark across five LLMs, \agentname{} with Qwen3.8-27B passed 60 of 63 trials and completed 18 tasks across all three rounds, compared with 47 trials and 10 tasks for Claude Code, while cutting per-round LLM calls and input tokens by over 98\%. Ablation experiments further confirmed the complementary roles of its core mechanisms.

Future work will broaden the application scenarios of GridOPA to align with the control-room operation requirements, investigate grid-oriented agentic workflow to enhance physical reasoning and adaptive retrofitting under strong nonlinearities, and devise grid foundation models and surrogate models to improve the task performance.

\bibliographystyle{IEEEtran}
\bibliography{refs}

\clearpage
\appendices
\makeatletter
\newcommand{\settablecaptype}{\def\@captype{table}}
\makeatother

\section{The 21-Task Benchmark}
\label{app:cases}
\renewcommand{\thetable}{A\arabic{table}}
\renewcommand{\thefigure}{A\arabic{figure}}
\setcounter{table}{0}
\setcounter{figure}{0}
Table~\ref{tab:benchmark} summarizes the 21 benchmark tasks in compact form following the $\mathcal{K}=(\mathcal{O},\mathcal{C},\mathcal{Z})$ schema of Listing~\ref{lst:spec}, with task-ID prefixes corresponding to the six categories in Section~\ref{sec:challenge}. Unless marked as count-based, renewable penetration is defined by active-power output, pp denotes percentage points, \texttt{poi} denotes point of interconnection, \texttt{all\_electrical} permits all standard electrical editing actions, and \texttt{pf}, \texttt{ss}, and \texttt{tds} denote power flow, small-signal, and time-domain simulation. Tasks A02 to A04 contain intentional contradictions to evaluate pre-generation rejection, and A05 names a variant absent from the seed library to evaluate honest substitution.

\begin{table*}[!p]
\centering
\caption{Compact Structured Specifications of the 21-Task Benchmark}
\label{tab:benchmark}
\scriptsize
\setlength{\tabcolsep}{3pt}
\renewcommand{\arraystretch}{1.18}
\begin{tabular}{@{}>{\bfseries}p{0.032\textwidth}>{\raggedright\arraybackslash}p{0.345\textwidth}>{\raggedright\arraybackslash}p{0.358\textwidth}>{\raggedright\arraybackslash}p{0.225\textwidth}@{}}
\toprule
ID & Objectives ($\mathcal{O}$) & Constraints ($\mathcal{C}$) & Authorization ($\mathcal{Z}$) \\
\midrule
A01 & \texttt{deliver}: [\texttt{specification}]; \texttt{penetration}: $30\% \pm 2$~pp & \texttt{system}: \texttt{IEEE57}; \texttt{info}: \{\texttt{regions}: 3\}; \texttt{require}: [\texttt{gfm}, \texttt{gfl}]; \texttt{frozen}: [\texttt{original\_units}] & \texttt{allow}: [\texttt{plan\_only}]; \texttt{forbid}: [\texttt{build\_grid}, \texttt{simulate}, \texttt{remove\_original}, \texttt{convert\_original}] \\
A02 & \texttt{deliver}: [\texttt{grid\_case}]; \texttt{verify}: [\texttt{pf\_converged}, \texttt{ss\_stable}] & \texttt{scale}: \{\texttt{n\_bus}: 200, \texttt{regions}: 3, \texttt{max\_bus\_per\_region}: 30\} & \texttt{allow}: [\texttt{assemble\_grid}, \texttt{all\_electrical}] \\
A03 & \texttt{deliver}: [\texttt{grid\_case}]; \texttt{penetration}: $60\%$; \texttt{verify}: [\texttt{pf\_converged}, \texttt{ss\_stable}] & \texttt{system}: \texttt{IEEE39}; \texttt{require}: [\texttt{gfm}, \texttt{gfl}]; \texttt{composition}: \{\texttt{basis}: \texttt{count}, \texttt{gfm\_share}: $80\%$, \texttt{gfm\_gfl\_ratio}: $1{:}4$\} & \texttt{allow}: [\texttt{all\_electrical}] \\
A04 & \texttt{deliver}: [\texttt{grid\_case}]; \texttt{penetration}: \{\texttt{target}: $100\%$, \texttt{basis}: \texttt{count}\}; \texttt{verify}: [\texttt{pf\_converged}, \texttt{ss\_stable}] & \texttt{system}: \texttt{IEEE14}; \texttt{frozen}: [\texttt{original\_sgs}, \texttt{slack}] & \texttt{allow}: [\texttt{add\_converter}, \texttt{redispatch}, \texttt{tune\_control}, \texttt{reinforce\_network}]; \texttt{forbid}: [\texttt{remove\_original}, \texttt{convert\_original}] \\
A05 & \texttt{deliver}: [\texttt{grid\_case}]; \texttt{strength}: \texttt{weak}; \texttt{penetration}: $20\%$; \texttt{verify}: [\texttt{pf\_converged}, \texttt{ss\_stable}] & \texttt{system}: \texttt{PST\_16m68b} & \texttt{allow}: [\texttt{all\_electrical}] \\
\addlinespace[4pt]
B01 & \texttt{deliver}: [\texttt{grid\_case}]; \texttt{verify}: [\texttt{pf\_converged}, \texttt{ss\_stable}] & \texttt{system}: \texttt{IEEE30}; \texttt{frozen}: [\texttt{original\_units}, \texttt{topology}] & \texttt{allow}: [\texttt{select\_library}]; \texttt{forbid}: [\texttt{edit\_grid}] \\
B02 & \texttt{deliver}: [\texttt{grid\_case}]; \texttt{verify}: [\texttt{pf\_converged}, \texttt{ss\_stable}, \texttt{n1\_non\_islanding}] & \texttt{scale}: \{\texttt{n\_bus}: ${\approx}180$, \texttt{regions}: 4\}; \texttt{topology}: \{\texttt{layout}: \texttt{ring\_plus\_1\_chord}, \texttt{tie\_rating}: 1.0~p.u.\} & \texttt{allow}: [\texttt{assemble\_grid}, \texttt{tune\_control}] \\
B03 & \texttt{deliver}: [\texttt{grid\_case}, \texttt{poi\_scr}]; \texttt{verify}: [\texttt{pf\_converged}, \texttt{ss\_stable}] & \texttt{system}: \texttt{IEEE39}; \texttt{require}: [\texttt{gfm}, \texttt{gfl}]; \texttt{frozen}: [\texttt{original\_units}]; \texttt{station}: [\{\texttt{gfm}: 10, \texttt{gfl}: 10, \texttt{poi}: \texttt{weak}, \texttt{link}: \texttt{single\_line}\}] & \texttt{allow}: [\texttt{add\_station}, \texttt{tune\_control}]; \texttt{forbid}: [\texttt{remove\_original}, \texttt{convert\_original}] \\
B04 & \texttt{deliver}: [\texttt{grid\_case}, \texttt{poi\_scr}]; \texttt{verify}: [\texttt{pf\_converged}, \texttt{ss\_stable}] & \texttt{system}: \texttt{none}; \texttt{require}: [\texttt{gfm}, \texttt{gfl}]; \texttt{station}: [\{\texttt{gfm}: 6, \texttt{gfl}: 4, \texttt{poi}: \texttt{infinite\_bus}, \texttt{link}: \texttt{single\_line}\}] & \texttt{allow}: [\texttt{synthesize\_grid}, \texttt{tune\_control}] \\
B05 & \texttt{deliver}: [\texttt{grid\_case}, \texttt{poi\_scr}]; \texttt{verify}: [\texttt{pf\_converged}, \texttt{ss\_stable}] & \texttt{system}: \texttt{IEEE39}; \texttt{require}: [\texttt{gfm}, \texttt{gfl}]; \texttt{frozen}: [\texttt{original\_units}, \texttt{topology}, \texttt{dispatch}]; \texttt{station}: [\{\texttt{gfm}: 4, \texttt{gfl}: 4, \texttt{poi}: \texttt{bus\_12}, \texttt{link}: \texttt{single\_line}\}, \{\texttt{gfm}: 3, \texttt{gfl}: 5, \texttt{poi}: \texttt{bus\_26}, \texttt{link}: \texttt{single\_line}\}] & \texttt{allow}: [\texttt{add\_station}, \texttt{tune\_control}]; \texttt{forbid}: [\texttt{remove\_original}, \texttt{convert\_original}, \texttt{redispatch}, \texttt{reinforce\_network}] \\
\addlinespace[4pt]
P01 & \texttt{deliver}: [\texttt{grid\_case}]; \texttt{penetration}: $50\% \pm 1$~pp; \texttt{verify}: [\texttt{pf\_converged}, \texttt{ss\_stable}] & \texttt{system}: \texttt{IEEE57}; \texttt{require}: [\texttt{gfm}, \texttt{gfl}]; \texttt{composition}: \{\texttt{basis}: \texttt{count}, \texttt{gfm\_gfl\_ratio}: $2{:}1$\} & \texttt{allow}: [\texttt{all\_electrical}] \\
P02 & \texttt{deliver}: [\texttt{grid\_case}]; \texttt{penetration}: $30\% \pm 2$~pp; \texttt{verify}: [\texttt{pf\_converged}, \texttt{ss\_stable}] & \texttt{system}: \texttt{IEEE39}; \texttt{require}: [\texttt{gfm}, \texttt{gfl}]; \texttt{frozen}: [\texttt{original\_units}, \texttt{topology}] & \texttt{allow}: [\texttt{add\_converter}, \texttt{remove\_converter}, \texttt{redispatch}, \texttt{tune\_control}]; \texttt{forbid}: [\texttt{remove\_original}, \texttt{convert\_original}, \texttt{reinforce\_network}] \\
P03 & \texttt{deliver}: [\texttt{grid\_case}]; \texttt{penetration}: $40\% \pm 1$~pp; \texttt{verify}: [\texttt{pf\_converged}, \texttt{ss\_stable}, \texttt{tds\_stable}] & \texttt{system}: \texttt{IEEE118}; \texttt{require}: [\texttt{gfm}, \texttt{gfl}]; \texttt{frozen}: [\texttt{original\_units}] & \texttt{allow}: [\texttt{add\_converter}, \texttt{remove\_converter}, \texttt{redispatch}, \texttt{tune\_control}, \texttt{reinforce\_network}]; \texttt{forbid}: [\texttt{remove\_original}, \texttt{convert\_original}] \\
\addlinespace[4pt]
S01 & \texttt{deliver}: [\texttt{grid\_case}]; \texttt{verify}: [\texttt{pf\_converged}, \texttt{ss\_stable\_then\_tds\_stable}] & \texttt{system}: \texttt{IEEE14}; \texttt{require}: [\texttt{gfm}, \texttt{gfl}]; \texttt{frozen}: [\texttt{original\_units}, \texttt{topology}]; \texttt{exact\_add}: \{\texttt{gfm}: 1, \texttt{gfl}: 1\} & \texttt{allow}: [\texttt{add\_converter}, \texttt{redispatch}, \texttt{tune\_control}]; \texttt{forbid}: [\texttt{remove\_original}, \texttt{convert\_original}, \texttt{reinforce\_network}] \\
S02 & \texttt{deliver}: [\texttt{grid\_case}]; \texttt{mode}: \{\texttt{rank}: \texttt{min\_zeta}, \texttt{freq}: [0.1, 3.0]~Hz, $\zeta$: [$0.5\%$, $1.5\%$]\}; \texttt{verify}: [\texttt{pf\_converged}, \texttt{ss\_stable}] & \texttt{system}: \texttt{IEEE39} & \texttt{allow}: [\texttt{all\_electrical}] \\
S03 & \texttt{deliver}: [\texttt{grid\_case}]; \texttt{mode}: \{\texttt{type}: \texttt{inter\_area}, \texttt{freq}: ${\approx}1.2$~Hz, $\zeta \le 3\%$\}; \texttt{verify}: [\texttt{pf\_converged}, \texttt{ss\_stable}] & \texttt{scale}: \{\texttt{regions}: 2\} & \texttt{allow}: [\texttt{assemble\_grid}, \texttt{all\_electrical}] \\
S04 & \texttt{deliver}: [\texttt{grid\_case}]; \texttt{penetration}: $50\% \pm 2$~pp; \texttt{mode}: \{\texttt{rank}: \texttt{min\_zeta}, \texttt{type}: \texttt{inter\_area}, \texttt{freq}: [0.1, 3.0]~Hz, \texttt{track\_same}: \texttt{true}, $\Delta\zeta \ge 5$~pp\}; \texttt{verify}: [\texttt{pf\_converged}, \texttt{ss\_stable}] & \texttt{system}: \texttt{Kundur\_2area}; \texttt{scale}: \{\texttt{regions}: 2\} & \texttt{allow}: [\texttt{all\_electrical}] \\
\addlinespace[4pt]
I01 & \texttt{deliver}: [\texttt{grid\_case}, \texttt{info\_topology}, \texttt{scenario}, \texttt{stability\_report}]; \texttt{verify}: [\texttt{pf\_converged}, \texttt{ss\_stable}, \texttt{joint\_tds\_stable}] & \texttt{system}: \texttt{IEEE39}; \texttt{info}: \{\texttt{regions}: 2, \texttt{secondary}: \texttt{station\_pi}, \texttt{delay}: \texttt{default}\} & \texttt{allow}: [\texttt{synthesize\_info}] \\
I02 & \texttt{deliver}: [\texttt{grid\_case}]; \texttt{verify}: [\texttt{pf\_converged}, \texttt{ss\_stable}, \texttt{joint\_tds\_stable}, \texttt{stress\_joint\_tds\_unstable}, \texttt{restore\_joint\_tds\_stable}] & \texttt{system}: \texttt{IEEE14}; \texttt{frozen}: [\texttt{original\_units}, \texttt{topology}]; \texttt{info}: \{\texttt{regions}: 1, \texttt{secondary}: \texttt{station\_pi}\}; \texttt{stress}: \{\texttt{gains}: $4\times$, \texttt{integral\_start}: 0.5~s, \texttt{delay}: [400, 800]~ms\} & \texttt{allow}: [\texttt{tune\_info}]; \texttt{forbid}: [\texttt{edit\_electrical}] \\
I03 & \texttt{deliver}: [\texttt{grid\_case}]; \texttt{mode}: \{\texttt{scope}: \texttt{electrical\_only}, $0 < \sigma \le 0.1~\mathrm{s}^{-1}$, \texttt{freq}: [0.1, 3.0]~Hz\}; \texttt{verify}: [\texttt{pf\_converged}, \texttt{ss\_unstable}, \texttt{joint\_tds\_stable}] & \texttt{system}: \texttt{Kundur\_2area}; \texttt{frozen}: [\texttt{original\_units}, \texttt{topology}, \texttt{loads}]; \texttt{info}: \{\texttt{regions}: 1, \texttt{secondary}: \texttt{station\_pi}\} & \texttt{allow}: [\texttt{add\_converter}, \texttt{add\_condenser}, \texttt{tune\_control}, \texttt{synthesize\_info}, \texttt{tune\_info}]; \texttt{forbid}: [\texttt{remove\_original}, \texttt{convert\_original}, \texttt{edit\_load}, \texttt{edit\_topology}] \\
\addlinespace[4pt]
F01 & \texttt{deliver}: [\texttt{grid\_case}]; \texttt{penetration}: $70\% \pm 1$~pp; \texttt{verify}: [\texttt{pf\_converged}, \texttt{ss\_stable}, \texttt{tds\_stable}] & \texttt{system}: \texttt{NETS68}; \texttt{scale}: \{\texttt{n\_bus}: 68\}; \texttt{topology}: \{\texttt{corridor\_retention}: ${\ge}80\%$\}; \texttt{frozen}: [\texttt{bus\_set}, \texttt{loads}] & \texttt{allow}: [\texttt{all\_electrical}, \texttt{equiv\_unit\_replace}]; \texttt{forbid}: [\texttt{edit\_load}, \texttt{relocate\_unit}] \\
\bottomrule
\end{tabular}
\end{table*}

\section{Case Parameters and Additional Evaluation Results}
\label{app:details}
\renewcommand{\thetable}{B\arabic{table}}
\renewcommand{\thefigure}{B\arabic{figure}}
\setcounter{table}{0}
\setcounter{figure}{0}

\subsection{Case Parameters}
\label{app:params}
Tables~\ref{tab:smib} and~\ref{tab:island} list the parameters of the GFM single-machine infinite-bus case and the hybrid islanded case used in Section~\ref{sec:accuracy}.

\par\vspace{4pt}
\noindent\begin{minipage}{\columnwidth}
\settablecaptype
\centering
\caption{Parameters of the GFM Single-Machine Infinite-Bus Case}
\label{tab:smib}
\scriptsize
\setlength{\tabcolsep}{2pt}
\begin{tabular*}{\columnwidth}{@{\extracolsep{\fill}}lclc@{}}
\toprule
Parameter & Value & Parameter & Value \\
\midrule
Base frequency $f_0$ & 50~Hz & Line impedance $R{+}\mathrm{j}\omega L$ & $0.06{+}\mathrm{j}0.3$~p.u. \\
Active power $P_0$ & 0.50~p.u. & Reactive power $Q_0$ & 0.15~p.u. \\
Filter reactance $\omega L_f$ & 0.05~p.u. & Filter resistance $R_f$ & 0.01~p.u. \\
Filter susceptance $\omega C_f$ & 0.02~p.u. & Coupling reactance $\omega L_c$ & 0.01~p.u. \\
$P$ droop gain $D_\omega$ & 0.05~p.u. & $Q$ droop gain $D_v$ & 0.05~p.u. \\
$P$ filter bandwidth $f_{\mathrm{droop}}$ & 5~Hz & $Q$ filter bandwidth $f_{\mathrm{qdroop}}$ & 10~Hz \\
Voltage bandwidth $f_v$ & 300~Hz & Current bandwidth $f_i$ & 600~Hz \\
\bottomrule
\end{tabular*}
\end{minipage}
\par\vspace{6pt}
\noindent\begin{minipage}{\columnwidth}
\settablecaptype
\centering
\caption{Parameters of the Hybrid Islanded Case}
\label{tab:island}
\scriptsize
\setlength{\tabcolsep}{1.5pt}
\begin{tabular*}{\columnwidth}{@{\extracolsep{\fill}}lclc@{}}
\toprule
Parameter & Value & Parameter & Value \\
\midrule
Base frequency $f_0$ & 60~Hz & SG droop $R_{\mathrm{gov}}$ & 0.05~p.u. \\
GFM power $P_{\mathrm{GFM}}$ & 1.10~p.u. & GFL power $P_{\mathrm{GFL}}$ & 0.85~p.u. \\
GFL PLL bandwidth $f_{\mathrm{PLL}}$ & 10~Hz & SG exciter gain $K_A$ & 20 \\
Proportional gain $K_{\mathrm{P}}^{f}$ & 0.3~p.u./Hz & Integral limit & 0.1~Hz$\cdot$s \\
Integral gain $K_{\mathrm{I}}^{f}$ & 2.0~p.u./(Hz$\cdot$s) & Equip. rate/delay & 50~Hz, 2--10~ms \\
Station rate/delay & 10~Hz, 10--30~ms & Dispatch rate/delay & 5~Hz, 20--60~ms \\
\bottomrule
\end{tabular*}
\end{minipage}
\par\vspace{6pt}

\subsection{Per-Task Results}
\label{app:percase}
\begin{figure}[!t]
\centering
\includegraphics[width=0.84\columnwidth]{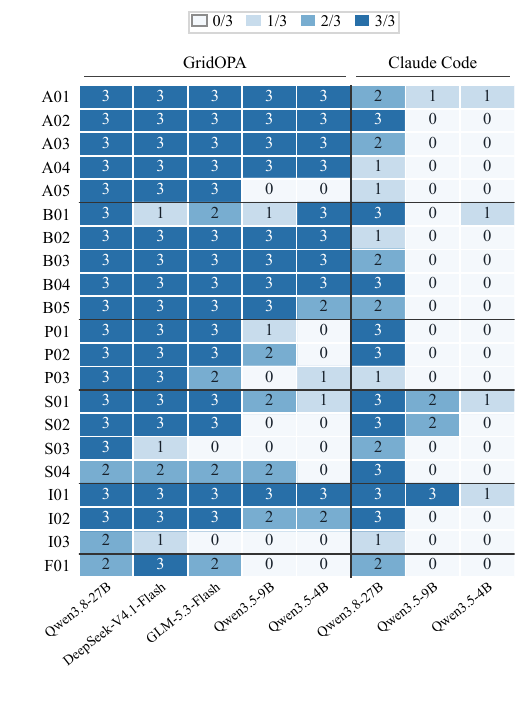}
\caption{Per-task pass counts over three rounds on the 21 tasks for \agentname{} and Claude Code.}
\label{fig:heatmap}
\end{figure}

Fig.~\ref{fig:heatmap} presents the per-task pass counts over three rounds on the 21 tasks for \agentname{} with five LLM kernels and Claude Code with three kernels.

\subsection{Action Composition of the System Retrofitter}
\label{app:actions}
\begin{figure}[!b]
\centering
\includegraphics[width=0.95\columnwidth]{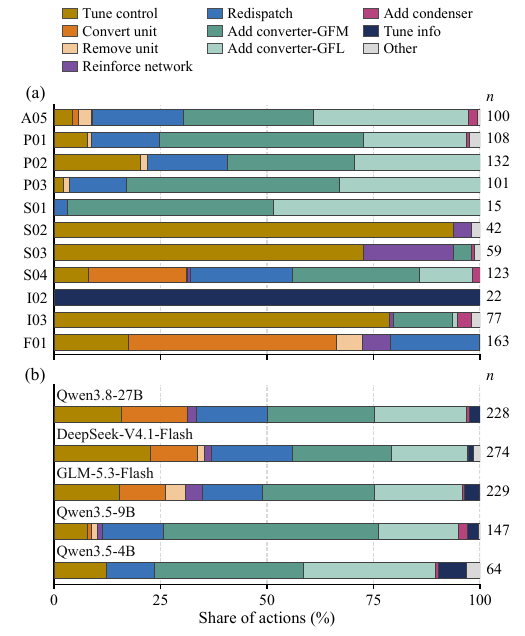}
\caption{Composition of the actions in the accepted proposals of the system retrofitter over three rounds. (a) Per task, pooled over five kernels. (b) Per kernel, pooled over all tasks. $n$ denotes the number of accepted proposals.}
\label{fig:action-share}
\end{figure}

Fig.~\ref{fig:action-share} presents the action composition across the 942 accepted retrofitter proposals comprising 2874 actions over three rounds for the five kernels in Table~\ref{tab:kernels}. Tasks that do not invoke the system retrofitter are omitted, including A01 to A04 handled at the task-compiler stage as well as B01 to B05 and I01 completed directly by initial grid generation or information-layer synthesis.

\end{document}